\documentclass{article}

\PassOptionsToPackage{numbers, compress}{natbib}

\usepackage[dblblindworkshop, final]{neurips_2026}  
\makeatletter
\renewcommand{\@noticestring}{NewInML Workshop at the 40th Conference on Neural Information Processing Systems (NeurIPS 2026), Paris, France, 2026.}
\makeatother%

\usepackage[utf8]{inputenc}
\usepackage[T1]{fontenc}
\usepackage{hyperref}
\usepackage{url}
\usepackage{booktabs}
\usepackage{amsfonts}
\usepackage{amsmath}
\usepackage{graphicx}
\usepackage{xcolor}
\graphicspath{{figures/}}

\title{Where Does the Alignment Lie?\\
What Language Models and Reading Brains Actually Share}

\author{%
  Maria K. Tzevelekou$^{1}$ \quad
  Alexandros Barmperis$^{1,2}$ \quad
  George K. Matsopoulos$^{1}$ \\[0.5em]
  $^{1}$Biomedical Engineering Laboratory, National Technical University of Athens \\
  $^{2}$Archimedes Research Unit \\[0.4em]
  \texttt{el22631@mail.ntua.gr} \quad
  \texttt{\{amparmperis, gmatsopoulos\}@biomed.ntua.gr}
}
\begin{document}
\maketitle

\begin{abstract}
Language models can predict neural activity recorded during reading, and this is frequently interpreted as evidence that models and human brains process language in similar ways. However, prediction alone does not explain what is being shared. We therefore ask which model features are responsible for this predictive alignment, testing the question at the word level where semantic effects can be distinguished from sentence-level topic. We evaluate Pythia and Gemma-3 against word-level EEG recorded during natural reading (ZuCo 2.0), and use sparse autoencoders (SAEs) to decompose the observed alignment while applying confound controls, permutation tests, held-out validation, and a language-free baseline. Three main findings emerge. First, a position-and-word-rate baseline (PWR), containing no linguistic information, predicts EEG at least as well as every model we evaluate. Second, the band with the strongest raw score, beta2 ($r=0.19$), loses 76\% of its score after confound control, indicating that the apparent effect primarily reflects word position rather than linguistic processing. Third, the features that remain after all controls are structural: they correspond to sentence boundaries and grammatical function words, which are not explained by tokenization, and carry part of the score, since ablating them lowers it while ablating random features does not. Within Gemma-3, this structural component increases with model scale before reaching a plateau, but it never becomes semantic and never outperforms PWR. Thus, word-level EEG-LLM alignment is genuine and interpretable, but its content is structural rather than semantic, and it does not surpass a language-free baseline even for modern models.
\end{abstract}

\section{Introduction}

Language models can obtain high brain scores; that is, their internal representations can predict neural activity recorded during language processing. These results are therefore interpreted as evidence that language models and human brains share a predictive mechanism for language \citep{schrimpf_neural_2021,
goldstein_shared_2022}, and this interpretation is sometimes extended to the claim that such models function as cognitive models of language. The dominant account is that the observed alignment reflects genuine linguistic processing that is, to a substantial degree, semantic \citep{schrimpf_neural_2021,
kolbl_prediction_2026, guo_saemap_2026}.

However, a strong brain score does not by itself justify this interpretation. Two systems may correlate because they represent the same low-level structural properties; even when those properties have little or nothing to do with meaning. Examples include a word's position within a sentence, the speed at which it is read, and its frequency. Further, recent studies demonstrate that simple confounds can perform comparably to trained models and can even explain the performance of untrained models \citep{hadidi_spurious_2026}. Other work finds that surprisal from larger models predicts reading behavior less effectively and performs poorly for function words \citep{oh_why_2022}. Consequently, a correlation between model representations and neural activity may appear genuine, while still failing to reflect linguistic content.

We therefore pose a more specific question than simply asking whether a model can predict the reading brain: does the alignment reflect meaning or structure? 

Two methodological choices allow us to investigate this distinction. First, we work at the word level using EEG collected during natural reading \citep{hollenstein_zuco_2020}, which is significant, as sentence-level fMRI cannot clearly distinguish processing of individual words from effects associated with sentence topic. Second, rather than reducing alignment to a single overall score, we decompose the shared signal into interpretable directions using sparse autoencoders \citep{cunningham_sparse_2023, bricken_monosemanticity_2023}. This allows us to examine what the alignment actually consists of.

Our results indicate that the shared signal is structural; it reflects word position, sentence boundaries, and grammatical function words, progressing toward grammatical structure as models grow but never reaching lexical meaning. Moreover, a baseline with no language information predicts it at least as well as every model we evaluate.

Our contributions are:
\begin{enumerate}
\item We show that a language-free baseline predicts word-level EEG at least as well as every model tested. This means that model-brain alignment cannot, by itself, be interpreted as evidence that the two systems share a language-processing mechanism.
\item We demonstrate that beta2, the highest-scoring band, loses 76\% of its score following confound control and drops below alpha1 and theta2. This identifies the original beta2 alignment as primarily reflecting word position.
\item Using SAEs, we identify the surviving alignment as structural, particularly involving sentence boundaries and grammatical function words rather than lexical semantics. We perform this decomposition on word-level EEG while explicitly comparing against a language-free baseline, producing a result that contrasts with concurrent fMRI research attributing alignment to semantic features \citep{guo_saemap_2026}.
\item We show that the surviving features are not explained by how words are split into tokens, and that the brain score depends on them: removing their directions from the representation lowers the controlled score, while removing matched random features does not.
\item Within Gemma-3 (270M to 12B), the structural component grows with model size and then plateaus, but never becomes semantic. Pythia shows a similar trend, but its SAEs use a different hook, so we do not compare the two families directly.

\end{enumerate}

\begin{figure}[t]
\centering
\includegraphics[width=0.85\linewidth]{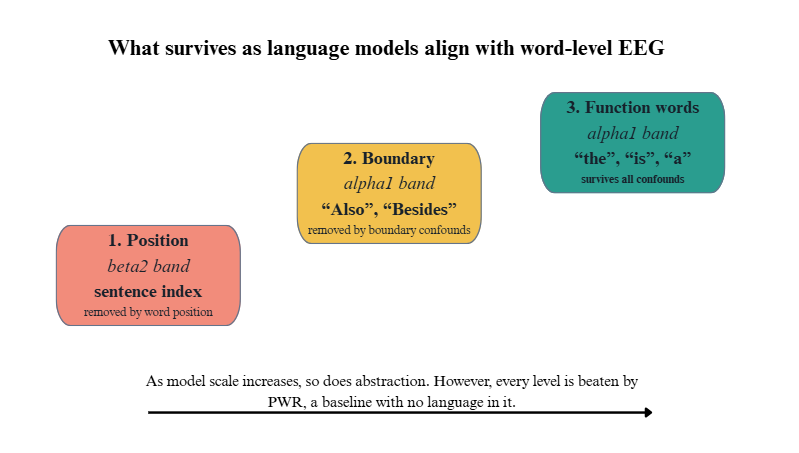}
\caption{The alignment ladder. Features shared between language models and word-level reading EEG climb from word position to sentence boundaries to grammatical function words. Lower levels vanish under their confounds; the top level survives every control but never becomes semantic, and every level is matched or beaten by the language-free PWR baseline.}
\label{fig:teaser}
\end{figure}

Figure~\ref{fig:teaser} summarizes the progression examined in this paper: as language models become more capable, the features they share with the reading brain move from word position to sentence boundaries and then to grammatical function words, but they never reach lexical semantics and never outperform the language-free baseline.

\section{Related work}

\paragraph{Brain encoding of language.}
Encoding-model approaches predict neural responses using features derived from presented stimuli \citep{van_gerven_primer_2017, mitchell_predicting_2008, wehbe_aligning_2014}. Brain-score studies have demonstrated that trained language models can predict cortical responses effectively \citep{schrimpf_neural_2021}, while ECoG research has interpreted the shared signal in terms of predictive processing \citep{goldstein_shared_2022}. However, the functional significance of this model-brain alignment remains debated \citep{merlin_when_2026}.

\paragraph{Confounds and critiques.} Several methodological factors can inflate reported alignment, including shuffled data splits, extraction biases, and confounds associated with word position and reading rate. Once these variables are controlled, much of the apparent alignment can disappear, and untrained models may perform nearly as well as trained models \citep{hadidi_spurious_2026}. Surprisal generated by larger models can also fail to predict reading times accurately and can systematically mispredict function words \citep{oh_why_2022}. At the same time, evidence suggests that structural processing occurs before meaning-related processing during reading \citep{fallon_language_2024}.

\paragraph{Sparse autoencoders.} Sparse autoencoders decompose model activations into sparse, overcomplete collections of features that can be more interpretable or monosemantic than individual neurons \citep{bricken_monosemanticity_2023,
cunningham_sparse_2023, gao_scaling_2024}. Large-scale open SAE collections are now available \citep{lieberum_gemmascope_2024, sharkey_open_2025}, and these features are sufficiently interpretable to permit comparisons with the organization of human concepts \citep{fedzechkina_expertlens_2025}. Two concurrent studies have used SAEs to investigate brain-LLM alignment, although both operate on fMRI data. One reports that semantic features account for 94\% of peak encoding and reproduce cortical semantic topography \citep{guo_saemap_2026}; another develops sparse encoding models that incorporate surprisal as a predictor \citep{lepori_interpreting_2026}. Our approach differs along three important dimensions: we use word-level EEG rather than sentence-level fMRI, explicitly control for confounds, and include a language-free baseline. Whereas the fMRI work identifies surviving alignment as semantic, our results indicate that it is structural.

\section{Data and methods}

\paragraph{Data.}
ZuCo 2.0 contains EEG and eye-tracking recordings from 18 adults who read 349 English Wikipedia sentences at their own pace \citep{hollenstein_zuco_2020, hollenstein_zuco_2018}. Eye fixations from each participant allow the continuous EEG recording to be divided into word-level segments, making it possible to examine alignment within sentences rather than  across different topics. For every word and each of eight frequency bands, we calculate band power over the total-reading-time window, and as band-power distributions have a heavy right tail, values are log-transformed. They are then z-scored separately within each participant to account for differences in individual EEG amplitudes, averaged across participants to produce a group-level target, and demeaned within each sentence.

Within-sentence demeaning removes the between-sentence component, which largely corresponds to topic information that a model could predict from lexical content without  processing individual words. In addition, a word is only included when at least three participants fixated on it, preventing a group-average value from being determined by only one or two noisy readers. Importantly, however, every word remains available to the model in its complete sentence context, meaning that exclusion occurs only when constructing the neural target.

\paragraph{Pre-registered target.}
Before evaluating any models, we specified the reading window, target band, normalization procedure, and cross-validation grouping, recording these choices in advance. This ordering is significant since selecting these parameters after observing model performance could effectively tune the target toward the model and make brain-score claims difficult to falsify.

The frequency band was selected according to two criteria. First, reliability was assessed using each band's split-half noise ceiling, corrected with the Spearman-Brown formula. The strongest band reaches approximately $r=0.33$, which is comparable to the fMRI and ECoG noise ceilings associated with prominent brain-score findings \citep{schrimpf_neural_2021}. Second, independence was required: a band could only be used if its strongest correlation with any eye-tracking measure of reading behavior remained below 0.10. This prevents the neural target from simply acting as a proxy for how long or how frequently participants looked at a word.

Gamma1 has the highest reliability but fails this independence criterion and is therefore excluded; consequently, beta2 was  selected as the pre-registered primary band. Word position is considered a stimulus property rather than a reading-behavior measure, so it is not removed during this screening step. Instead, it is controlled during scoring, where its role is subsequently exposed by the confound analysis.

\paragraph{Models and features.}
We evaluate two open model families for which pretrained SAEs are available across multiple model sizes. Pythia includes 70M, 160M, and 410M parameter models \citep{biderman_pythia_2023}, and as these models were trained on the same data in the same order, model size is the principal differentiating factor. Gemma-3 also includes 270M, 1B, 4B, and 12B models \citep{gemma_team_gemma3_2025}, allowing us to extend the scaling analysis to more recent model generations.

For every sentence, each model performs a forward pass over the complete text rather than over a sequence containing only the words fixated by participants, which preserves each token's authentic contextual information. We extract residual-stream representations at every layer, since previous evidence suggests that alignment often peaks at intermediate layers. 

\paragraph{Scoring.}
We map model features to the neural target using nested ridge regression and block-grouped 7-fold cross-validation. Folds are grouped according to ZuCo article blocks, as they are the same across participants, preventing sentence topic from leaking between training and test sets. Model predictions are demeaned within sentence and evaluated using fold-averaged Fisher-z Pearson correlations ($r_{\text{primary}}$). For the controlled score, $r_{\text{ctrl}}$, an eight-variable matrix is regressed out of both the model features and neural target. The variables are word length, frequency, surprisal, coverage, position, sentence order, reading time, and fixation count.

\paragraph{Language-free baselines.}
PWR is deliberately constructed without language; it only uses word position and reading rate, represented through smoothed positional codes, a positional ramp, and word rate. It does not contain textual information, or learned representations, thus providing the comparison that decides our first result: if PWR predicts the EEG as well as a model does, the model's brain score cannot on its own be read as evidence of shared language, because a predictor that does no language at all reproduces the same neural signal. 

\paragraph{Sparse autoencoders.}
We use pretrained SAEs operating on model representations: EleutherAI \texttt{sparsify} for Pythia, following \citet{gao_scaling_2024}, and Gemma Scope 2 for Gemma-3 \citep{lieberum_gemmascope_2024}. For each SAE feature, we calculate its correlation with the neural band for each word, both before and after controlling for the eight nuisance variables. Statistical significance is assessed using block permutations with a family-wise threshold. We then apply two additional analyses designed to distinguish structural effects: controls for boundaries and punctuation, including sentence-initial and sentence-final position, period termination, punctuation, and abbreviations, and held-out survival testing in which features identified on training blocks are evaluated again on held-out blocks.

\paragraph{Tokenization and ablation checks.}
Two further checks test the alpha1 features that survive boundary control. 

\emph{Tokenization:} a word's representation is the mean over its tokens, so a feature could track whether a word is split into several tokens. We therefore repeat the survival test on single-token words only, recomputing the permutation threshold on that subset, and separately on all words with the word's token count added as a further confound. 

\emph{Ablation:} we remove the surviving features from the representation at the SAE's hook, $R_{\text{abl}} = R - F_S W_S$, where $F_S$ are the features' activations and $W_S$ their decoder directions, and recompute $r_{\text{ctrl}}$ with the boundary confounds included. Because the decoder is linear, this removes exactly the features' contribution and leaves the SAE reconstruction error in place. We compare the drop with ten random feature sets of the same size, matched on how often the features are active, and with the features that pass the eight confounds but fail boundary control.

\paragraph{Compute.}
Feature extraction and scoring were performed using individual consumer T4 GPUs through Colab and Kaggle, with Gemma-3-12B requiring device-map sharding across two T4 GPUs. All analyses relied exclusively on forward passes and pretrained SAEs.

\section{Results}

We follow the ladder of Figure~\ref{fig:teaser}, from position to boundaries to grammatical structure.

\subsection{Confound control changes the band ranking and reveals beta2 as positional}
\label{sec:collapse}

Controlling for confounds substantially changes which frequency bands appear to contain the strongest signal. For Gemma-3-4B, beta2 initially has the highest raw score, with $r_{\text{primary}}=0.186$ at layer 9. Once the eight confounds are regressed out, however, its score falls to $r_{\text{ctrl}}=0.044$, corresponding to a 76\% reduction. Beta1 similarly declines by 66\%. In contrast, alpha1 changes only slightly, from $0.169$ to $0.170$, while theta2 decreases from $0.133$ to $0.130$.

\begin{figure}[t]
\centering
\includegraphics[width=0.65\linewidth]{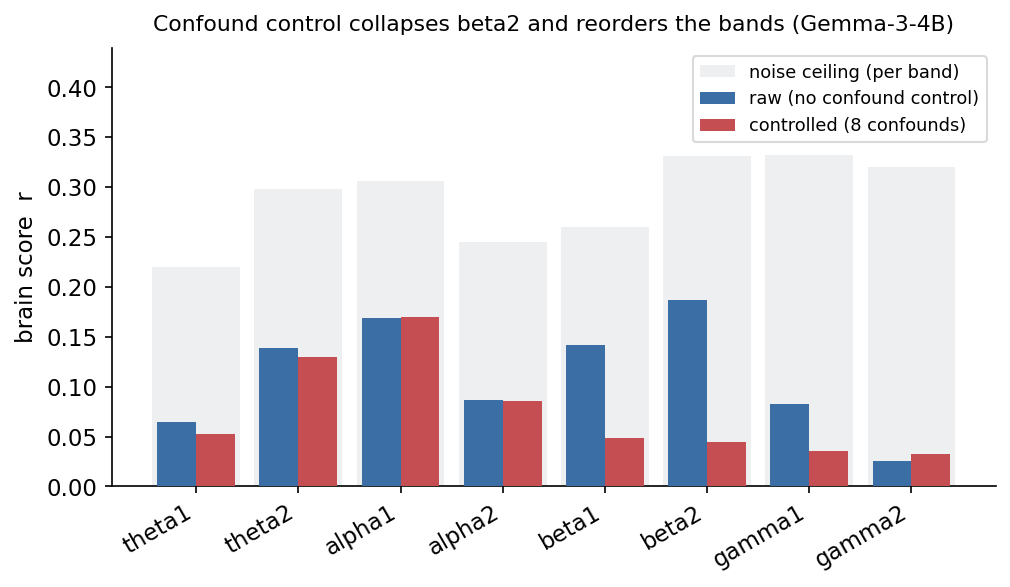}
\caption{Peak brain score per band, before and after confound control (Gemma-3-4B). Beta2 loses 76\% under control and drops below alpha1 and theta2, marking it as word position. Grey is the split-half noise ceiling; all bands reach $p<0.01$ (block permutation, BH-FDR).}
\label{fig:f2}
\end{figure}

As a result, the ordering reverses after confound control: alpha1 and theta2 become the strongest bands rather than beta2 (Figure~\ref{fig:f2}). Since the confound matrix explicitly contains word position and beta2 loses nearly all of its predictive power when position is removed, the original beta2 score is best explained by positional information rather than by a response to the linguistic content of the word. The same collapse appears in Pythia-410M, where beta2 falls from $0.198$ to $0.064$ while alpha1 holds at $0.146$ (see the appendix).

\subsection{A language-free baseline outperforms every model}
\label{sec:pwr}

\begin{figure}[t]
\centering
\includegraphics[width=0.65\linewidth]{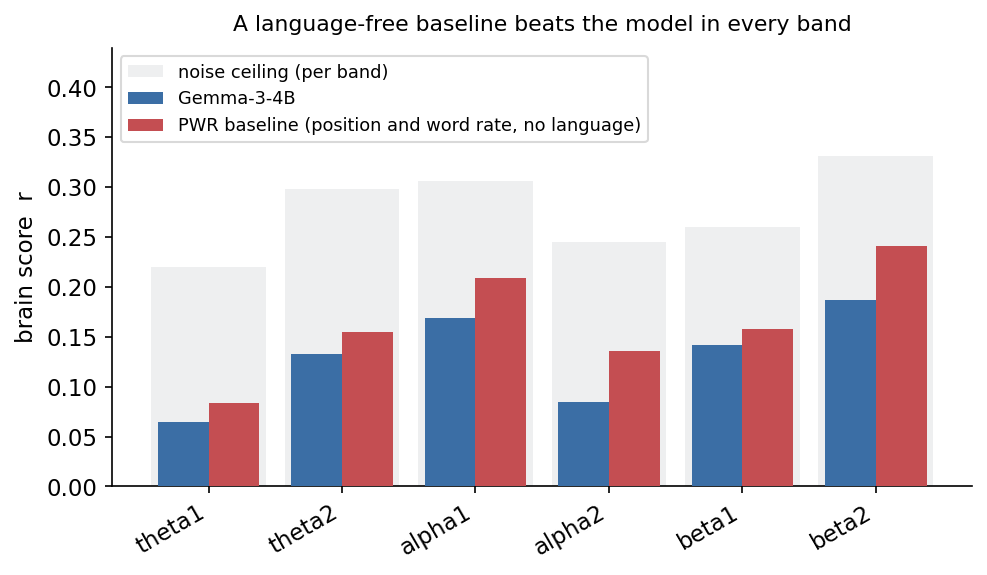}
\caption{Gemma-3-4B versus the language-free PWR baseline, per band. PWR wins in all six bands. Grey is the split-half noise ceiling; all bands reach $p<0.01$ (block permutation, BH-FDR).}
\label{fig:f3}
\end{figure}

A predictor containing no linguistic information can reproduce the model-level alignment. Across every frequency band we examine, PWR predicts the EEG at least as well as the LLM. For Gemma-3-4B, using the best model layer for each band, the model obtains $0.169$ for alpha1 compared with $0.209$ for PWR. For beta2, the corresponding values are $0.186$ for the model and $0.241$ for PWR. The model therefore fails to outperform PWR in any of the six bands examined (Figure~\ref{fig:f3}, Appendix, Table~\ref{tab:bands}). The three Pythia models (70M, 160M, 410M) give the same result: PWR's correlation exceeds the model's in every band for every size (see the appendix, Table~\ref{tab:pythia_pwr}).

\subsection{Sparse features identify boundaries and grammatical function words as the surviving alignment}
\label{sec:sae}

\begin{figure}[t]
\centering
\includegraphics[width=0.95\linewidth]{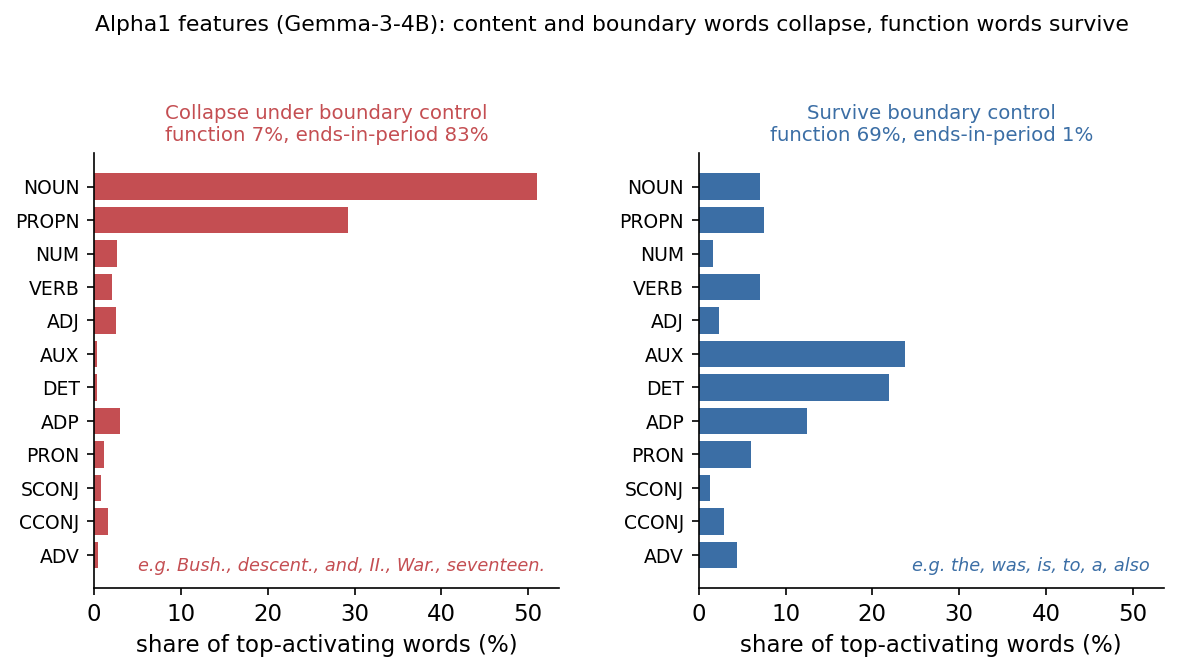}
\caption{Part-of-speech profile of alpha1 SAE features (Gemma-3-4B). Left: features removed by boundary control are period-terminated and boundary words. Right: surviving features are grammatical function words.}
\label{fig:f4}
\end{figure}

The SAE analysis shows that the remaining features are structural. In beta2, at most one SAE feature survives confound control at any layer for any model, which is consistent with the interpretation that beta2 primarily reflects word position. Alpha1 is different: features remain after the eight confounds are controlled, and these features also replicate on held-out data. However, they do not represent lexical meaning; instead, they reflect structural properties (Figure~\ref{fig:f4}).

In smaller models and earlier layers, surviving features respond to sentence-final words, words ending in periods, and sentence-initial connectives. These features disappear when boundary-related confounds are introduced. In Gemma-3-4B, the features that remain even after boundary control are associated with grammatical function words such as \emph{the, was, is, to, a}. Among the words that activate these features most strongly, 69\% belong to grammatical function-word parts of speech (AUX, DET, ADP, PRON), while only 1\% terminate in a period.

The features that disappear following boundary control show the opposite pattern: 83\% of their strongest activating words end in a period, including examples such as \emph{Bush., War., Florida.}. Taken across the models examined here, the surviving alignment therefore progresses toward increasingly abstract forms of structure, moving from position to sentence boundaries and finally to grammatical categories. At no point, however, do we identify a feature that tracks lexical meaning.

\subsection{The surviving features are not a tokenization effect, and the score depends on them}
\label{sec:checks}

\emph{Tokenization.} Of the 168 alpha1 features that survive boundary control across Pythia-70M, 160M, 410M and Gemma-3 270M, 1B and 4B, 139 (83\%) still pass the full test on single-token words alone, which are 76--79\% of the words, and 163 (97\%) keep their sign with at least half the threshold. With token count added as a further confound, all 168 survive (Appendix, Table~\ref{tab:checks}). The surviving features therefore do not track how words are split into tokens.

\emph{Ablation.} Removing the surviving features lowers the boundary-controlled alpha1 score in every Gemma-3-4B SAE layer, by 9--21\% (median 13\%), and in Pythia-160M and 410M by a median of 14\% and 12\%, respectively. In Gemma-3-1B the median drop is 7\% and in 270M 4\%, so within Gemma the effect grows with model size. In 40 of 42 layers of these five models, the drop exceeds that of all ten random sets; removing a random set changes the score by less than 1\%. Also, removing the features that fail boundary control changes the score by a median of 0--2\%, and the smallest models show a small effect (Pythia-70M: median 3\%, 2 of 5 layers; Gemma-3-270M: median 4\%, from 1--5 features per layer). This shows that the brain score depends on the surviving directions; it does not show that the model uses them to process language, and because the features were selected on the same data, part of the drop is expected by construction.

\subsection{The grammatical component increases and then plateaus with model scale}
\label{sec:scale}

\begin{figure}[t]
\centering
\includegraphics[width=0.72\linewidth]{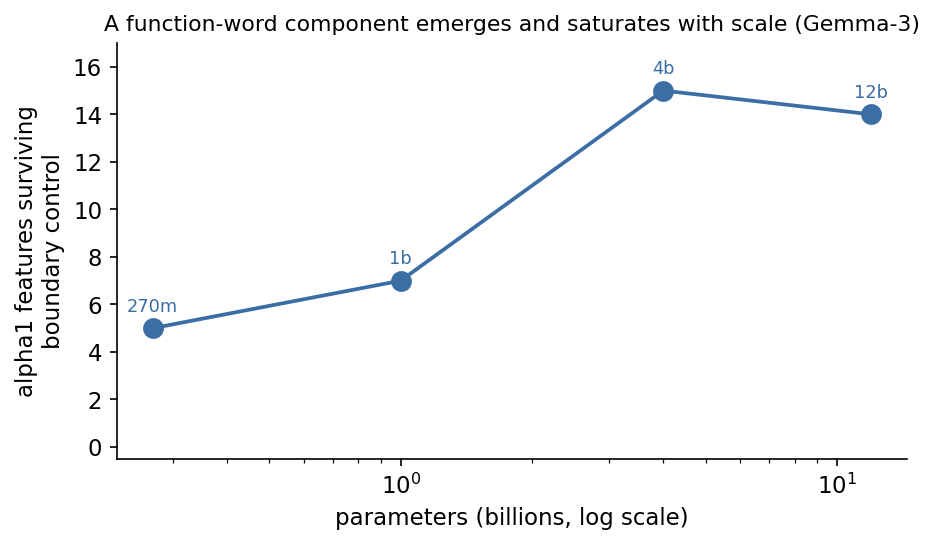}
\caption{Alpha1 features surviving boundary control and held-out replication, by Gemma-3 size. The structural component grows with scale and then plateaus (4B and 12B similar). Pythia shows a few generalizing survivors, but with a different SAE hook, so the cross-family gap is not read as pure scaling. No model beats PWR.}
\label{fig:f5}
\end{figure}

The structural component changes with model size within a model family, although comparisons across families are difficult to interpret. When we count alpha1 features that survive boundary control and successfully replicate out of sample, the three Pythia models produce few features that generalize. Gemma-3, in contrast, increases from 5 surviving features in the 270M model, to 7 in the 1B model, and then to 15 in the 4B model before reaching 14 in the 12B model. Held-out replication ranges from 0.5 to 1.0 (Figure~\ref{fig:f5}).

Within Gemma-3, where the same residual-stream SAE setup is used across model sizes, the pattern is therefore one of growth followed by saturation. Although the difference between Pythia and Gemma-3 is suggestive, we do not interpret it directly as a scaling effect. The two families differ in their SAE hooks: Pythia uses MLP-output features whereas Gemma uses residual-stream features. As a result, model family, training quality, and SAE hook cannot be separated in this comparison.

\section{Discussion}

Our findings provide a more specific interpretation of word-level EEG-LLM alignment. The alignment itself is real, reproducible, and sufficiently interpretable to identify its contents. However, those contents are word position, sentence boundaries, and grammatical class rather than word meaning. This helps reconcile the strong brain scores reported in previous work with the critique that such scores may be misleading \citep{hadidi_spurious_2026}: the correlations are not necessarily spurious, but the information producing them is structural rather than semantic.

Our conclusion differs from concurrent fMRI studies that attribute model-brain alignment to semantic features \citep{guo_saemap_2026, lepori_interpreting_2026}, although the findings are not necessarily contradictory. Those studies use sentence-level fMRI, in which a substantial portion of the signal can reflect topic. This is precisely the between-sentence component that our within-sentence demeaning procedure removes. In addition, neither study directly compares model performance against a language-free baseline.

Our claim is therefore intentionally specific: for word-level EEG, once word position and topic are controlled and a no-language baseline is included, the features that remain are structural. We are not claiming that semantic alignment does not exist in fMRI. Rather, within the word-level EEG setting and under the controls used here, we find no evidence of semantic alignment up to the model sizes examined.

Two broader methodological implications follow. First, the choice of baseline can be more informative than statistical significance alone. Every band in our analysis reaches significance relative to a permutation null, yet no band allows the model to outperform PWR. Relying on significance alone would therefore support an incorrect interpretation of the result. Second, SAEs provide a way to move beyond a single scalar brain score by exposing named and testable features. This makes it possible to distinguish a structural source of alignment from a semantic one rather than simply assuming which type of information produces the score, and to test whether the score depends on those features by removing them.

\paragraph{Limitations.}
Several limitations constrain the conclusions. First, the analysis relies on a single dataset, ZuCo 2.0, and models up to 12B parameters, so larger models or other datasets could reveal semantic alignment. Second, band power is a coarse neural target; an event-specific measure such as the N400 would test semantic processing more directly. Third, the cross-family comparison confounds SAE hook with model scale, so our scaling interpretation is restricted to Gemma-3. Fourth, the ablation is applied after the forward pass and on the data used to select the features, so it shows that the brain score depends on them, not that the model uses them. Finally, the SAE analysis is exploratory: surviving-feature counts are based on one run per model and should be tested through pre-registered replication.

\section{Conclusion}

Where does model-brain alignment actually lie? Our results point to structure rather than meaning. Word-level EEG-LLM alignment is genuine, but the shared information concerns grammatical structure rather than semantics. A language-free baseline matches or exceeds the performance of every model we test. Within Gemma-3, increasing model scale strengthens the structural component until it plateaus, but this additional structure does not become semantic and does not allow the models to outperform the language-free baseline. Lastly, the surviving features are not a tokenization effect, and removing them lowers the brain score while removing matched random features does not.

Sparse autoencoders make it possible to inspect the content underlying a brain score rather than treating the score as an unexplained measure of similarity. Our results therefore suggest that before interpreting a model-brain correlation as evidence that a model and the brain share a language mechanism, researchers should first determine what features produce that correlation and compare the model against a baseline that contains no language information.
\begin{ack}
This work has been partially supported by project MIS 5154714 of the National Recovery and Resilience Plan Greece 2.0 funded by the European Union under the NextGenerationEU Program.
\end{ack}

\bibliographystyle{plainnat}
\bibliography{thesis}

\appendix

\section*{Appendix: Additional Results}

\begin{figure}[h]
\centering
\includegraphics[width=0.82\linewidth]{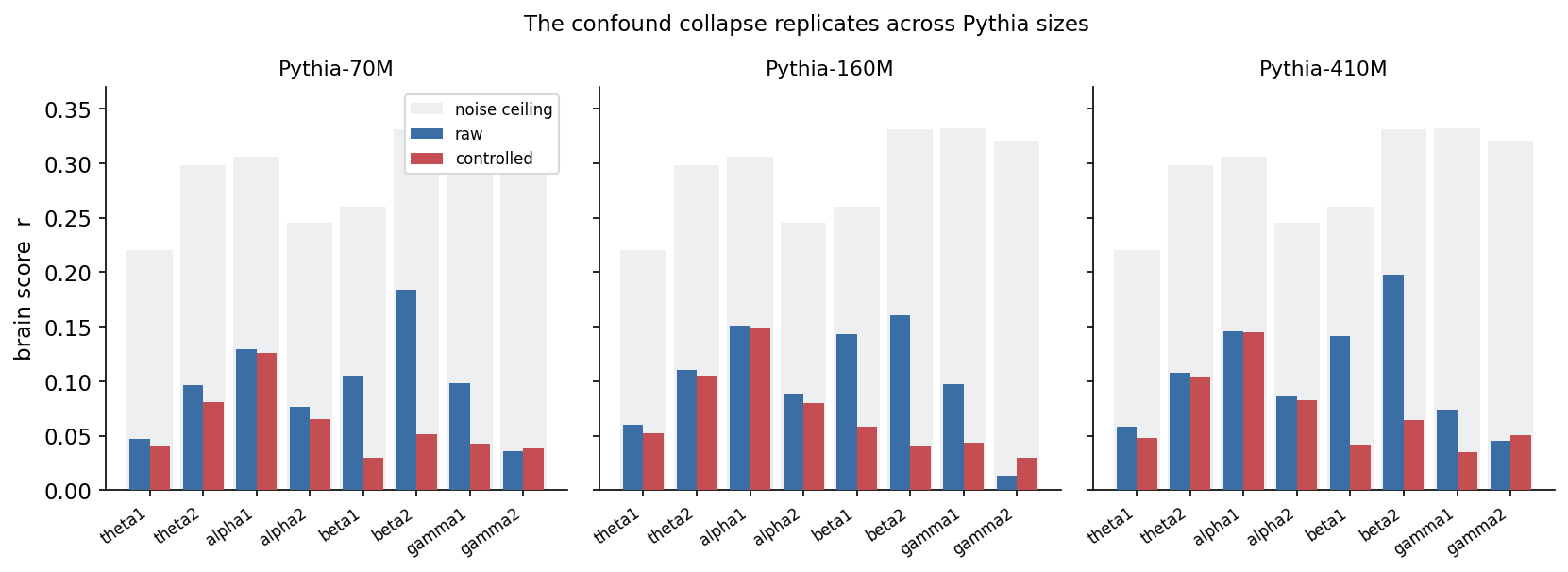}
\caption{Peak brain score per band, before and after confound control, for Pythia
70M, 160M, and 410M. In every size the beta bands collapse while alpha1 and theta2
survive, as in Gemma-3-4B (Figure~\ref{fig:f2}). Grey is the per-band noise ceiling.}
\label{fig:pythia}
\end{figure}

The confound collapse and the baseline comparison reported for Gemma-3-4B also hold
for Pythia. Figure~\ref{fig:pythia} shows the dense encoding scores for Pythia-70M,
160M, and 410M across all eight bands, before and after confound control. In every
size the beta bands collapse (beta2 falls from $0.184$ to $0.051$ at 70M, $0.160$ to
$0.041$ at 160M, and $0.198$ to $0.064$ at 410M) while alpha1 and theta2 are
essentially unchanged. Table~\ref{tab:pythia_pwr} reports the raw model and PWR
correlations at alpha1 and beta2 for all three sizes; PWR's correlation is higher in
every band shown, and in all eight bands of the full run, matching the Gemma-3-4B
result. At the sparse-feature level, the Pythia SAEs yield few alpha1
features that survive boundary control and replicate out of sample.

\begin{table}[h]
\caption{Model versus language-free baseline for the Pythia sizes, best layer per
band. PWR's correlation exceeds the model's in every band shown. Values are
Pearson $r$.}
\label{tab:pythia_pwr}
\centering
\small
\begin{tabular}{lcccc}
\toprule
Model & alpha1 $r_{\text{LLM}}$ & alpha1 $r_{\text{PWR}}$ & beta2 $r_{\text{LLM}}$ & beta2 $r_{\text{PWR}}$ \\
\midrule
Pythia-70M  & 0.130 & 0.210 & 0.184 & 0.240 \\
Pythia-160M & 0.151 & 0.210 & 0.160 & 0.240 \\
Pythia-410M & 0.146 & 0.210 & 0.198 & 0.240 \\
\bottomrule
\end{tabular}
\end{table}

\begin{table}[h]
\caption{Summary by frequency band for Gemma-3-4B using the best layer for each band. $r_{\text{LLM}}$ denotes the model score, $r_{\text{PWR}}$ the score of the language-free baseline, and $r_{\text{ctrl}}$ the confound-controlled model score. PWR performs better in every band, while beta2 and beta1, the two strongest raw bands, largely disappear following confound control.}
\label{tab:bands}
\centering
\small

\begin{tabular}{lccccc}
\toprule
Band & Layer & $r_{\text{LLM}}$ & $r_{\text{PWR}}$ & $r_{\text{ctrl}}$ & PWR wins \\
\midrule
Theta1 & 21 & 0.065 & 0.084 & 0.053 & Yes \\
Theta2 & 12 & 0.133 & 0.155 & 0.130 & Yes \\
Alpha1 & 18 & 0.169 & 0.209 & 0.170 & Yes \\
Alpha2 & 12 & 0.084 & 0.135 & 0.086 & Yes \\
Beta1  & 10 & 0.142 & 0.157 & 0.049 & Yes \\
Beta2  &  9 & 0.186 & 0.241 & 0.044 & Yes \\
\bottomrule
\end{tabular}
\end{table}

\begin{table}[t]
\caption{Tokenization and ablation checks for alpha1 features that survive boundary control, pooled over SAE layers. Single-token: features that still pass on single-token words only (in brackets: same sign and at least half the threshold). Drop: median relative drop of the boundary-controlled score when the features are removed (in brackets: random sets of the same size, matched on activity). Beats random: layers where the drop exceeds that of all ten random sets ($p=1/11$ per layer).}
\label{tab:checks}
\centering
\small
\begin{tabular}{lccccc}
\toprule
Model & Survivors & Single-token & With token count & Drop (random) & Beats random \\
\midrule
Pythia-70M   &   6 &  5 (6)   &   6 &  3\% (0\%) & 2/5 \\
Pythia-160M  &  31 & 26 (30)  &  31 & 14\% (0\%) & 10/10 \\
Pythia-410M  &  61 & 48 (59)  &  61 & 12\% (0\%) & 19/20 \\
Gemma-3-270M &  11 & 11 (11)  &  11 &  4\% (0\%) & 4/4 \\
Gemma-3-1B   &  19 & 17 (18)  &  19 &  7\% (0\%) & 3/4 \\
Gemma-3-4B   &  40 & 32 (39)  &  40 & 13\% (0\%) & 4/4 \\
\bottomrule
\end{tabular}
\end{table}

\end{document}